\documentclass[conference]{IEEEtran}

\usepackage[utf8]{inputenc}
\usepackage[T1]{fontenc}
\usepackage{cite}
\usepackage{amsmath,amssymb,amsfonts}
\usepackage{graphicx}
\usepackage{booktabs}
\usepackage{xcolor}
\usepackage{url}
\usepackage{placeins}
\usepackage[hidelinks]{hyperref}

\title{Propose, Refine and Merge: A Cascade for\\Solar Filament Instance Segmentation\\[4pt]
{\large A Solution to the Solar Filament Segmentation Challenge 2026}}

\author{\IEEEauthorblockN{Richmond Azumah, Charan Tej Peeriga, Foungnigue Coulibaly, Sheikh Tijan Hydara, Amirthavarshani Mahadevan}
\IEEEauthorblockA{Department of Computer Science, Georgia State University, Atlanta, GA, USA\\
\{razumah1, cpeeriga1, fcoulibaly3, shydara1, amahadevan2\}@student.gsu.edu}}

\begin{document}

\maketitle

\begin{abstract}
Solar filaments are thin, faint structures on full-disk H$\alpha$ images, and the Solar Filament Segmentation
Challenge 2026 scores each one as a separate instance with Panoptic Quality (PQ). The labels are noisy: one
expert scored against the others reaches only PQ 0.344. We describe how our team moved from semantic baselines
(a U-Net with Dice 0.631 but public PQ 0.23) to a cascade that separates the three decisions an instance
segmenter must make. A YOLO11 model and a native-resolution U-Net \emph{propose} candidates generously; a
ResNet-34 U-Net \emph{refines} each candidate's mask from a 5-channel crop and predicts that mask's IoU; and a
score-ranked \emph{merge} keeps the best non-overlapping set. On a 5-fold out-of-fold evaluation over all 707
training images the cascade reaches PQ 0.460 (95\% CI 0.451--0.468), against 0.421 for YOLO alone, and it is
better on all five folds. An analysis of how the masks are ranked shows that, on YOLO proposals, the gain comes
from redrawn masks rather than from the predicted IoU, which matters only for the weaker U-Net proposals and the
final merge. The system placed 132nd of 1,458 teams (private PQ 0.37, public 0.40); we discuss why validation
overestimates the hidden-test score. Code, weights and an end-to-end notebook are public.
\end{abstract}


\begin{figure*}[t]
  \centering
  \includegraphics[width=\linewidth]{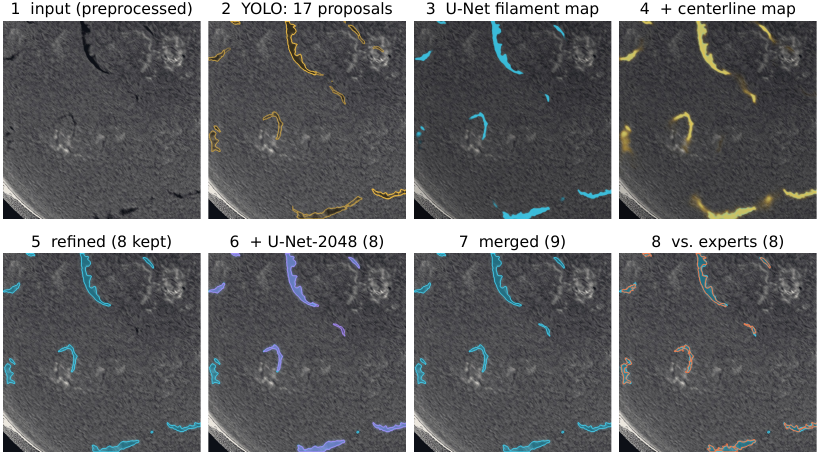}
  \caption{The cascade on one region of a held-out image (Learmonth, September 2013), read left to right, top
  then bottom. YOLO proposes 17 candidates (2, yellow; faint = low confidence). A U-Net paints filament and
  centerline maps (3--4). The refiner redraws every proposal and keeps 8 (5, cyan). A second, native-resolution
  U-Net adds its own refined masks (6, violet). The score-ranked merge leaves 9 filaments (7), compared with
  the experts' 8 in (8, orange outlines). On this image PQ rises from 0.53 (YOLO alone) to 0.65.}
  \label{fig:steps}
\end{figure*}

\section{Introduction}
\label{sec:intro}

Solar filaments are dense, cool plasma held above the solar surface by magnetic fields. In H$\alpha$ light they
appear as dark threads, and when one erupts it can launch a coronal mass ejection toward Earth. Tracking them
is useful for space-weather forecasting, and the MAGFiLO dataset~\cite{ahmadzadeh2024dataset} now provides
expert-reviewed filament polygons on GONG~\cite{harvey1996gong} full-disk images. The Solar Filament Segmentation
Challenge 2026~\cite{filament-segmentation-2026} asks for every filament as its own mask and scores
submissions with Panoptic Quality~\cite{kirillov2019panoptic},
\begin{equation}
  \mathrm{PQ}=\frac{\sum_{(p,g)\in\mathrm{TP}}\mathrm{IoU}(p,g)}{|\mathrm{TP}|+\tfrac12|\mathrm{FP}|+\tfrac12|\mathrm{FN}|}
  =\mathrm{SQ}\times\mathrm{RQ},
\end{equation}
where SQ is the mean IoU of matched pairs, RQ is an F1-like count term, and a prediction matches an annotated
filament when their IoU exceeds 0.5.

Three properties make the task hard. Filaments are thin (median width about 10 px on a $2048^2$ image) and
sparse, so downsampling erases them. Neighbouring filaments must stay separate and broken ones must stay whole,
because a merged or split filament fails the IoU test and costs a false positive \emph{and} a false negative.
And annotators disagree (Figure~\ref{fig:data}a): one expert scored against the others reaches only PQ 0.344.

Our first baselines treated the task as semantic segmentation: a small U-Net reached Dice 0.631 but only PQ
0.23 on the leaderboard, because one foreground map cannot separate filaments. This report describes the system
we built after that and submitted to the challenge. Our contributions are:
\begin{itemize}
  \item A \textbf{propose--refine--merge cascade} (Figure~\ref{fig:pipe}): generous proposals from two different
    models, an instance-conditioned refiner that redraws each proposal and predicts its IoU, and a score-ranked
    merge. It reaches out-of-fold PQ 0.460, above YOLO alone (0.421) on all five folds.
  \item An \textbf{analysis of where the gain comes from}: precision--recall curves, per-fold results, mask-quality
    distributions, and a comparison of ranking scores showing that the refiner's redrawn masks, not its
    self-grade, explain most of the improvement on YOLO proposals (Table~\ref{tab:ranking}).
  \item An \textbf{honest account of the leaderboard}: a 90-image board cannot rank models 0.01 apart, every
    validation score overestimates the private score, and a simpler public model scored higher in private
    (Figure~\ref{fig:lb}).
\end{itemize}
Code, pinned requirements, all 28 trained models and an end-to-end notebook are at
\url{https://github.com/hsfcoulibaly/aml_project} (directory \texttt{Azumah/}).

\section{Related work}
\label{sec:related}

Filament detection moved from thresholding and morphology~\cite{qu2005automatic} to deep networks: U-Nets on
full-disk H$\alpha$ images~\cite{zhu2019solar,zhu2025flat}, Mask R-CNN~\cite{he2017maskrcnn} for filament
instances~\cite{ahmadzadeh2019toward}, and detection followed by segmentation, where YOLO boxes supervise a
U-Net~\cite{diercke2024universal}; Butka et al.~\cite{butka2026survey} survey deep learning on solar structures. Most of
this work scores pixel masks (Dice, IoU), while PQ also rewards separating and counting filaments. For this
challenge, Ghosh~\cite{ghosh2026twostage} detects filaments with YOLO11m and segment each crop with a UNet++,
reporting validation PQ 0.415 and public PQ 0.37. Our refiner follows the same two-stage idea, but it is
conditioned on the proposal mask and on dense U-Net maps, and it scores its own output. The 10th-place team on
the private leaderboard~\cite{guillaume2026filament} also proposes broadly and then predicts each candidate's
IoU, with Mask2Former~\cite{cheng2022mask2former} proposers and a LightGBM~\cite{ke2017lightgbm} scorer.

\section{Data and evaluation protocol}
\label{sec:data}

\begin{figure*}[t]
  \centering
  \includegraphics[width=\linewidth]{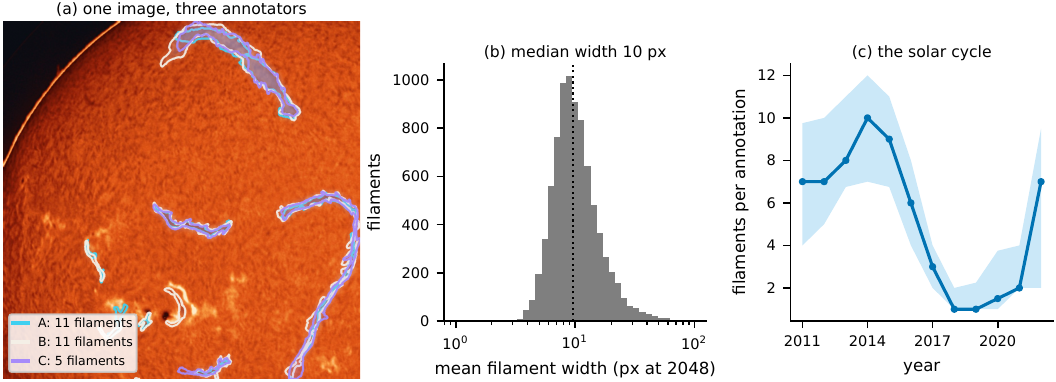}
  \caption{Why the task is hard. (a) One region drawn by three annotators who disagree on how many filaments
  there are (11, 11 and 5), where each ends and how far it extends. (b) Mean width of all 8,199 annotated
  filaments (area divided by skeleton length): median 10 px at native resolution, about 2.5 px at 512 px.
  (c) Filaments per annotation by year (median and interquartile range), following the solar cycle.}
  \label{fig:data}
\end{figure*}

\paragraph{Data.} The training set has 707 GONG H$\alpha$ images ($2048\times2048$, 8-bit) from six observatories,
January 2011 to August 2022, with 1 to 3 independent annotation sets each (1,154 sets, 8,199 filament polygons).
The 180 test images are unlabelled; about half score the public leaderboard and half the private one. Following
the rules, we use only the masks: the JSON spine, box and chirality fields are never used as training signal, and
centerlines are obtained by skeletonizing masks. Figure~\ref{fig:data} shows the three properties that shaped our
design: disagreement between annotators, thin filaments, and a filament count that follows the solar cycle
(median 10 per annotation in 2014, 1 in 2018--2019).

\paragraph{Pre-processing and targets.} We fit the solar disk with a circle, divide out radial limb darkening,
and stack the raw, limb-flattened and CLAHE~\cite{zuiderveld1994clahe} images as three channels, with the sky
set to zero; keeping the raw image leaves the photometric context to the network~\cite{stepanyuk2026datadriven}.
Instances from different annotation sets of an image are clustered (IoU $>0.2$ or $>50\%$ cover), and the
\emph{consensus} target keeps a filament drawn by at least half of the image's annotators.

\paragraph{Validation.} All annotation sets of a physical image stay in one fold. We use 5 folds stratified by
observatory and filament-count quartile (141--142 images each), and every learned stage is trained five times,
once per held-out fold, plus once on all data for the test set. Every number in Section~\ref{sec:results} is
\emph{out-of-fold} (OOF): each image is predicted by models that never saw it. We score each image against each
of its annotation sets and average, which estimates the expected score against an unknown single annotator.
Post-processing thresholds are tuned once on the pooled 707 images (tuning on one fold was 0.004 PQ optimistic).
Uncertainty is given as 95\% bootstrap confidence intervals over images (2,000 resamples, shared across systems
so that differences are paired) and as the spread across folds. Grouping by image does not remove temporal
leakage: about a quarter of validation images have a training image taken within 24 hours, so OOF scores are
mildly optimistic.

\section{Method}
\label{sec:method}

\begin{figure*}[t]
  \centering
  \includegraphics[width=\linewidth]{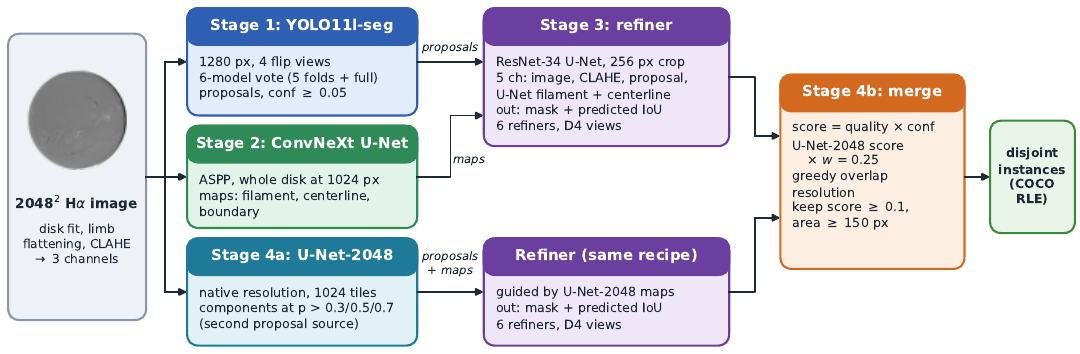}
  \caption{The final system. Two proposers (YOLO11l-seg and a native-resolution U-Net) generate candidates; a
  refiner guided by dense U-Net maps redraws each candidate and predicts its IoU; a score-ranked merge
  resolves overlaps.}
  \label{fig:pipe}
\end{figure*}

\paragraph{From baselines to instances.} Our baselines (Table~\ref{tab:main}, top) taught us where the problem
lies. A 1.9M-parameter U-Net at 512 px reached Dice 0.631 but public PQ 0.23; a COCO-pretrained YOLO11s-seg,
which predicts instances directly, reached 0.28; a ResNet-34 U-Net at 1024 px with its threshold tuned on PQ
reached validation PQ 0.410 and public 0.36. In its training curve the mask quality (SQ) flattened near 0.67
after six epochs while RQ kept rising: finding and separating filaments, not drawing their boundaries, was the
bottleneck. Figure~\ref{fig:pipe} shows the cascade we built in response.

\paragraph{Stage 1: propose with YOLO.} YOLO11l-seg~\cite{yolo11} (27.6M parameters, COCO-pretrained, one class)
is trained on consensus targets at 1280 px for 60 epochs with AdamW, a cosine schedule, 180$^\circ$ rotations,
flips and mosaic. Inference merges 4 flipped views by mask voting, and on the test set the 5 fold models and the
full model vote. Every instance with confidence $\ge 0.05$ is kept: a filament that is never proposed cannot be
recovered later.

\paragraph{Stage 2: dense guidance maps.} A U-Net~\cite{ronneberger2015unet} with a ConvNeXt-tiny
encoder~\cite{liu2022convnext} and a residual ASPP block~\cite{chen2017deeplab} sees the whole disk at 1024 px
and predicts three maps: filament probability (trained on the fraction of annotators marking each pixel),
centerline (dilated skeletons) and boundary. The loss combines weighted BCE, soft Dice and
clDice~\cite{shit2021cldice} on the filament map with BCE on the other two.

\begin{figure}[t]
  \centering
  \includegraphics[width=\columnwidth]{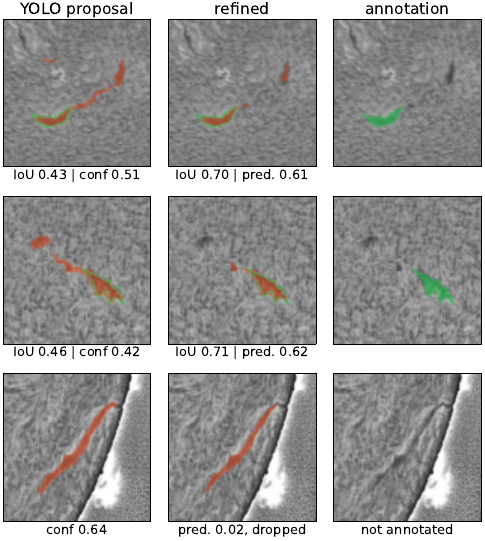}
  \caption{The refiner on held-out proposals (yellow: YOLO proposal, cyan: refined mask, orange: annotation).
  Top two rows: proposals that run into neighbouring structures (IoU 0.43 and 0.46, misses) are trimmed to the
  filament (0.70 and 0.71, matches); the predicted IoU (0.61, 0.62) tracks the true one. Bottom: a confident
  proposal on the solar limb that no expert drew receives a predicted IoU of 0.02.}
  \label{fig:refiner}
\end{figure}

\paragraph{Stage 3: instance-conditioned refiner.} For each proposal we crop a square around its box with
1.5$\times$ context (at least 128 px), resize it to $256\times256$, and stack five channels: the flattened and
CLAHE images, the proposal mask, and the filament and centerline maps. A U-Net with a ResNet-34
encoder~\cite{he2016resnet,iakubovskii2019smp} redraws the mask, and a scalar head predicts the IoU between that
mask and its target filament. Training crops come from three sources: every consensus filament with a corrupted
copy as the prior (down-up sampling, erosion, dilation, shifts, dropped segments, bleeding into a neighbour), real
OOF YOLO proposals matched at IoU $>0.2$, and up to 10 unmatched proposals per image as negatives with an empty
target and target IoU 0. The loss is BCE + Dice on the mask and a smooth L1 loss between the predicted and the
actual IoU of the refiner's own mask; we train 60 epochs with AdamW and average 6 refiners over the 8 dihedral
views at test time. Figure~\ref{fig:refiner} shows its two effects on held-out images.

\paragraph{Stage 4: second proposer and merge.} YOLO misses about a third of the filaments. A second U-Net with
the same architecture, trained at native 2048 px on 1024 px crops (U-Net-2048), is cut into connected components
at probabilities 0.3, 0.5 and 0.7 (near duplicates removed; confidence = mean probability), and each component is
refined by a second set of refiners trained with the same recipe on that U-Net's maps. All refined instances from
both sources are ranked by $\text{score}=\widehat{\mathrm{IoU}}\times\text{confidence}$, with the U-Net-2048
scores multiplied by $w=0.25$, and accepted greedily: an instance is dropped when less than half of it remains
uncovered by higher-ranked ones. We keep instances with score $\ge 0.1$ and area $\ge 150$ px.

\section{Results}
\label{sec:results}

\begin{table*}[t]
  \caption{Pooled 5-fold OOF results on all 707 training images (scored against every annotation set) and Kaggle
  scores (about 90 test images per board). Baselines were validated on their authors' own splits and are shown
  with their leaderboard scores only. Best in bold.}
  \label{tab:main}
  \centering
  \small
  \begin{tabular}{lcccccccc}
    \toprule
    System & PQ & 95\% CI & SQ & RQ & Prec. & Recall & Public & Private \\
    \midrule
    Expert vs.\ other experts & 0.344 & -- & 0.635 & 0.542 & 0.542 & 0.542 & -- & -- \\
    U-Net from scratch, 512 px & -- & -- & -- & -- & -- & -- & 0.23 & 0.22 \\
    YOLO11s-seg & -- & -- & -- & -- & -- & -- & 0.28 & 0.27 \\
    U-Net ResNet-34, 1024 px & -- & -- & -- & -- & -- & -- & 0.36 & 0.34 \\
    \midrule
    YOLO11l-seg & 0.421 & 0.412--0.428 & 0.662 & 0.635 & 0.669 & 0.605 & 0.35$^\dagger$ & 0.33$^\dagger$ \\
    U-Net-2048 & 0.419 & -- & 0.671 & 0.625 & 0.615 & 0.635 & -- & -- \\
    YOLO + refiner & 0.458 & 0.449--0.466 & \textbf{0.684} & 0.670 & \textbf{0.726} & 0.622 & 0.39 & \textbf{0.37} \\
    U-Net-2048 + refiner & 0.452 & 0.443--0.460 & 0.682 & 0.663 & 0.686 & 0.641 & 0.39 & 0.36 \\
    Final: both + merge & \textbf{0.460} & 0.451--0.468 & 0.682 & \textbf{0.674} & 0.698 & \textbf{0.653} & \textbf{0.40} & \textbf{0.37} \\
    \bottomrule
  \end{tabular}\\[2pt]
  {\footnotesize $^\dagger$ a single fold-0 model; the refined entries use the six-model YOLO ensemble.}
\end{table*}

\paragraph{Main comparison.} Table~\ref{tab:main} compares all systems on the same protocol. YOLO11l-seg alone
reaches 0.421 and the native-resolution U-Net about the same, 0.419, with the opposite balance (higher recall,
lower precision). Adding the refiner gives the largest gain: +0.037 PQ on YOLO proposals (paired 95\% CI +0.033
to +0.042), with SQ, precision and recall all rising, and +0.033 on U-Net-2048. Merging both refined sets gives
the best PQ, RQ and recall, 0.460; its gain over YOLO + refiner is small, +0.002 (paired CI $-0.002$ to $+0.006$),
but it holds on 4 of 5 folds and beats the refined U-Net-2048 by +0.008 (CI +0.004 to +0.012). Every system
exceeds the human reference because it is scored against all annotators and predicts what most of them draw.

\begin{figure*}[t]
  \centering
  \includegraphics[width=\linewidth]{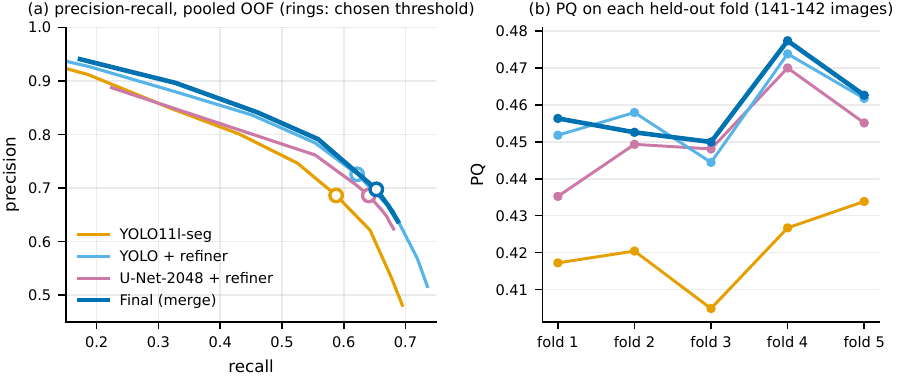}
  \caption{(a) Precision--recall curves from sweeping each system's score threshold (pooled OOF); rings mark the
  thresholds we use. (b) PQ on each held-out fold.}
  \label{fig:prfold}
\end{figure*}

\paragraph{What does the refiner contribute?} The refiner outputs a mask and a predicted IoU, so its gain could come
from either. Table~\ref{tab:ranking} re-ranks the same refined instances by three scores, tuning the threshold
and minimum area for each. On YOLO proposals, ranking by YOLO's confidence alone gives the same PQ (0.458) as
ranking by predicted IoU $\times$ confidence, and ranking by predicted IoU alone is worse (0.435). At the same
confidence threshold (0.3), refinement moves precision from 0.686 to 0.726 and recall from 0.588 to 0.622: redrawn
masks turn near-misses into matches. The predicted IoU matters where the proposer's own score is weak: for
U-Net-2048, whose confidence is a mean probability, it adds +0.022 PQ, and it is what lets the merge compare
instances from two different proposers.

\begin{table}[t]
  \caption{Ranking the refiner's output by different scores (pooled OOF PQ; threshold and minimum area tuned per
  row). The redrawn masks explain the gain on YOLO; the predicted IoU $\widehat{\mathrm{IoU}}$ helps the weaker
  U-Net-2048 proposals.}
  \label{tab:ranking}
  \centering
  \small
  \resizebox{\columnwidth}{!}{%
\begin{tabular}{lcc}
    \toprule
    Ranking score & YOLO + refiner & U-Net-2048 + refiner \\
    \midrule
    Proposer confidence only & \textbf{0.458} & 0.430 \\
    $\widehat{\mathrm{IoU}}\times$ confidence & \textbf{0.458} & 0.451 \\
    $\widehat{\mathrm{IoU}}$ only & 0.435 & \textbf{0.452} \\
    \midrule
    Proposer alone, no refiner & 0.421 & 0.419 \\
    \bottomrule
  \end{tabular}}
\end{table}

\begin{figure*}[t]
  \centering
  \includegraphics[width=\linewidth]{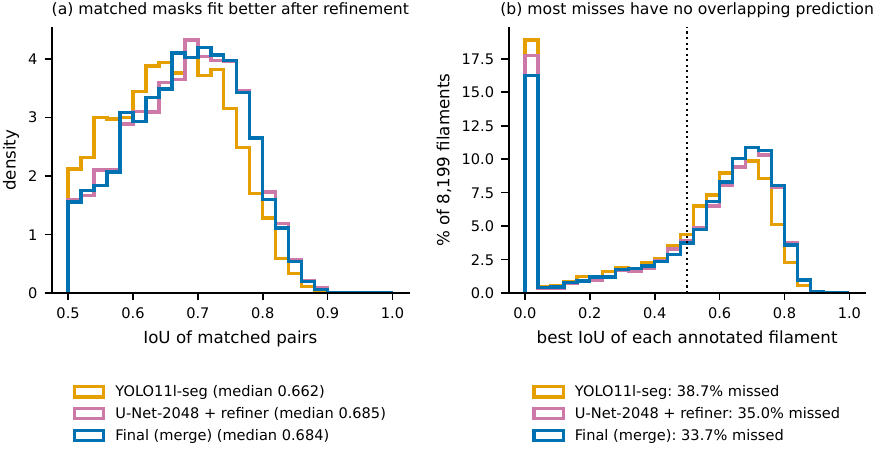}
  \caption{(a) IoU of matched prediction--annotation pairs. (b) Best IoU of each of the 8,199 annotated filaments
  with any prediction; left of the dotted line the filament is missed.}
  \label{fig:quality}
\end{figure*}

\paragraph{The whole trade-off, and consistency.} Figure~\ref{fig:prfold}a sweeps each system's score threshold.
The refiner lifts the whole precision--recall curve: at recall 0.60, precision rises from 0.67 to 0.74. The merge
adds about 0.01 precision up to recall 0.67 and nothing beyond. Figure~\ref{fig:prfold}b shows that the ordering
is not luck: YOLO alone is lowest on every fold, the refiner wins on 5 of 5 folds, and the merge beats YOLO +
refiner on 4 of 5. Fold-to-fold spread is about 0.01 (final $0.460\pm0.011$, mean $\pm$ std).

\begin{figure*}[t]
  \centering
  \includegraphics[width=\linewidth]{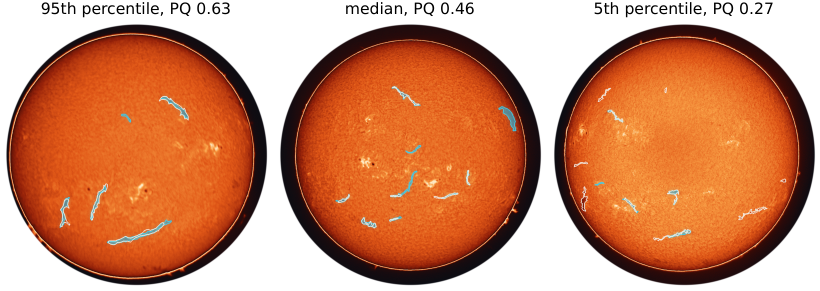}
  \caption{Final system on held-out images at the 95th, 50th and 5th percentile of per-image PQ (among images with
  at least 4 filaments). Cyan: predictions; white outline: first annotation set (PQ averages over all sets).}
  \label{fig:examples}
\end{figure*}

\paragraph{Mask quality and misses.} Refinement shifts the distribution of matched IoU upward for both proposers
(Figure~\ref{fig:quality}a): the median rises from 0.662 to 0.685 (Dice 0.796 to 0.813). The refined systems differ
mainly in how many filaments they find: the share of annotated filaments that no prediction covers at IoU $>0.5$
falls from 38.7\% (YOLO) to 35.0\% (refined U-Net-2048) and 33.7\% (final). Most remaining misses have no
overlapping prediction at all (Figure~\ref{fig:quality}b, the spike at 0): they are detection failures, not
boundary errors. Fragmentation (one filament split over several predictions) and over-merging stay below 4\% for
every system, without a dedicated topology stage.

\paragraph{Ablations.} Table~\ref{tab:abl} lists the variants we tried. Bridging broken filaments by their skeleton
endpoints adds only 0.001 once the refiner is in, because splitting is already rare. Training the guide U-Net
longer improved its own PQ on every fold but not the final PQ. Proposals cut from our own 1024 px U-Net
\emph{hurt} (0.442): they overlap the YOLO proposals and mostly add false positives. The native-resolution U-Net
errs differently, and at a quarter of the YOLO weight its instances fill gaps without displacing better masks; at
equal weight they do (0.451; Appendix, Figure~\ref{fig:thr}). Among the dead ends, MeshNet~\cite{fedorov2017meshnet}
(a 0.1M-parameter dilated network) and keeping only the five largest filaments per image both scored lower on the
public board (0.33 and 0.31).

\begin{table}[t]
  \caption{Ablations. Top: fold 0 (142 images, settings tuned on fold 0). Bottom: pooled 707-image OOF.}
  \label{tab:abl}
  \centering
  \small
  \resizebox{\columnwidth}{!}{%
\begin{tabular}{lcc}
    \toprule
    Variant & OOF PQ & Public \\
    \midrule
    U-Net alone (stage 2 maps as instances) & 0.406 & \\
    YOLO11l-seg alone & 0.417 & 0.35 \\
    \quad + refiner, 30 epochs, horizontal-flip TTA & 0.446 & \\
    \quad + endpoint-bridging fusion & 0.447 & 0.40 \\
    MeshNet refiner (7.5k parameters) & 0.448 & \\
    ResNet-34 refiner, 60 epochs, D4 & 0.456 & \\
    \quad + MeshNet ensemble, 6-model proposals & 0.457 & 0.39 \\
    \midrule
    YOLO + refiner (6-refiner vote) & 0.458 & 0.39 \\
    \quad guide U-Net trained 50 instead of 30 epochs & 0.458 & \\
    \quad + our 1024 px U-Net proposals ($w=0.25$) & 0.442 & \\
    U-Net-2048 + refiner alone & 0.452 & 0.39 \\
    YOLO + refiner + U-Net-2048, $w=1.0$ & 0.451 & \\
    YOLO + refiner + U-Net-2048, $w=0.25$ (final) & \textbf{0.460} & \textbf{0.40} \\
    \bottomrule
  \end{tabular}}
\end{table}

\paragraph{Qualitative results.} Figure~\ref{fig:examples} shows the final system on images at the 95th, 50th and
5th percentile of per-image PQ, chosen by rank rather than by hand. The failure case is typical: the annotator drew
many short, faint filaments and the system proposed almost none of them.

\begin{figure}[t]
  \centering
  \includegraphics[width=0.9\columnwidth]{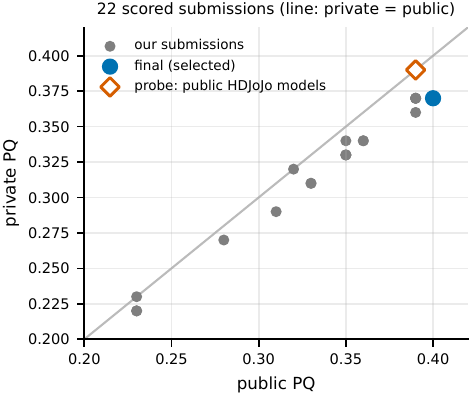}
  \caption{Public against private PQ for every scored submission (one 0.09 test omitted). Points below the line
  lost score in private. Blue: our selected final system. Diamond: a probe of public models from another team.}
  \label{fig:lb}
\end{figure}

\paragraph{Leaderboard.} The public board reports two decimals on about 90 images, so it cannot separate systems
0.01 apart: every refined variant from OOF 0.447 to 0.460 scored 0.39--0.40, and we selected the final system by
pooled OOF PQ instead. Figure~\ref{fig:lb} plots every scored submission. Almost all lost 0.01--0.03 from public to
private, and the final system scored 0.37 in private, rank 132 of 1,458 teams (public 0.40, rank 121); ranks 84 to
201 all show 0.37 at two decimals. One probe of the public models of the eventual 2nd-place
team~\cite{hdjojo2026models}, which we did not select, scored 0.39 on both boards. Compared with our submission, their public notebook's output predicts 16\% more
filaments on the test set; 86\% of our instances match one of theirs (IoU $>0.5$), and their extra instances are
mostly small and faint (median 606 px against 1,341 px for ours). The 1st, 2nd and 10th places scored 0.42, 0.41
and 0.39 in private.

\section{Discussion and limitations}
\label{sec:discussion}

\paragraph{Recall is the weakness.} The cascade fixes masks and removes false positives, but a third of the
annotated filaments are still missed, almost all because nothing proposed them. The proposers were trained on
consensus targets, which favours filaments that most annotators draw, and the refiner can only rescore and redraw
what it is given.

\paragraph{Validation overestimates the test score.} Pooled OOF PQ is 0.46, the private score 0.37. We have not
measured the cause and see three candidates. First, temporal leakage: 78\% of test images are within three days
of a training image, but grouping by image still lets near-identical days fall on both sides of our folds, so OOF
is optimistic. Second, a distribution shift: test images come slightly more often from 2019--2022 (12\% against
9\%), years on which OOF PQ is lowest (0.36), although this explains only about 0.005. Third, the target: if each
test image is scored against one annotator who also draws faint filaments, a model trained on consensus is too
cautious, which is consistent with the higher private score of the public models that predict more small
filaments.

\paragraph{The merge is small.} The second proposer's gain (+0.002 PQ) is within its uncertainty, and it costs a
second U-Net and six more refiners. Training one refiner on both proposal sources and learning the merge, instead
of fixing $w$, are natural next steps, together with stronger proposers such as the Mask2Former models used by the
10th-place team.

\paragraph{Cost.} On Kaggle (2$\times$ T4), one YOLO fold model trains in 1.5~h, one U-Net fold in about 1~h and
one refiner in 72~min. Running the full test pipeline on 180 images takes about 2~h on one RTX A2000 (40~s per
image), dominated by YOLO (12~s) and the U-Net-2048 maps (13~s).

\section{Conclusion}
Proposing generously and then refining each proposal beats a single-stage segmenter on this task: OOF PQ rises
from 0.421 to 0.458 on all five folds, and to 0.460 with a second proposer. The refiner's redrawn masks drive the
gain; its predicted IoU helps rank weaker proposals and combine sources. The open problems are recall on faint,
small filaments and a validation protocol that predicts the hidden-test score.

\appendix
\section{Additional results}

\begin{table}[t]
  \caption{OOF PQ per fold.}
  \label{tab:fold}
  \centering
  \small
  \resizebox{\columnwidth}{!}{%
\begin{tabular}{lcccc}
    \toprule
    Fold ($n$) & YOLO & YOLO + refiner & U-Net-2048 + refiner & Final \\
    \midrule
    1 (142) & 0.417 & 0.452 & 0.435 & \textbf{0.456} \\
    2 (142) & 0.420 & \textbf{0.458} & 0.449 & 0.453 \\
    3 (141) & 0.405 & 0.444 & 0.448 & \textbf{0.450} \\
    4 (141) & 0.427 & 0.474 & 0.470 & \textbf{0.477} \\
    5 (141) & 0.434 & 0.462 & 0.455 & \textbf{0.463} \\
    \midrule
    Mean $\pm$ std & $0.421 \pm 0.011$ & $0.458 \pm 0.011$ & $0.451 \pm 0.013$ & $0.460 \pm 0.011$ \\
    \bottomrule
  \end{tabular}}
\end{table}

\begin{figure}[t]
  \centering
  \includegraphics[width=\columnwidth]{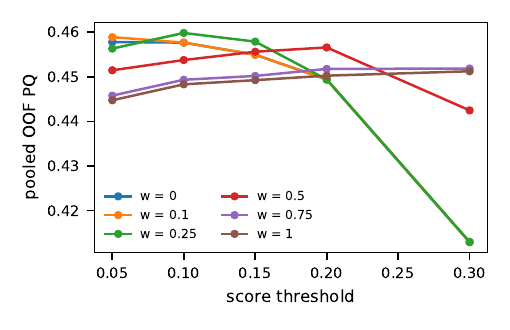}
  \caption{Pooled OOF PQ against the score threshold for each weight $w$ of the U-Net-2048 source (best minimum
  area per point). A low weight needs a low threshold (0.1); a high weight cannot recover the loss at any
  threshold from 0.05 to 0.3.}
  \label{fig:thr}
\end{figure}

\paragraph{Reproducibility.} \texttt{Azumah/scripts/run\_inference.sh} and \texttt{notebooks/07\_end\_to\_end.ipynb}
rebuild the submitted test predictions (\texttt{union\_c2r.csv}) from the public weights (median per-mask IoU 0.999 against the submitted
file). \texttt{report/neurips/make\_figures.py} regenerates the figures of this paper from the stored OOF
predictions.

\FloatBarrier

\section*{Author contributions}
R.A.\ built the YOLO proposer, guide U-Net, refiner, merge and PQ evaluator, and wrote the competition report.
C.T.P.\ built the PQ-tuned U-Net, the 7-day split, MeshNet, and the native-resolution U-Net with its refiner.
S.T.H.\ built the classical and U-Net baselines and the shared split. F.C.\ maintains the repository, built the
YOLO11s-seg baseline and contributed to the writing. A.M.\ did the EDA and data cleaning and proposed the research direction.

\section*{Use of AI tools}
The authors used Claude (Anthropic), an AI assistant, to write and debug much of the code in the public
repository and edit the text of this report.
The authors directed the work and take full responsibility for its content.

\section*{Acknowledgment}
The organization of the Filament Segmentation Challenge 2026 is partially supported by the U.S. National Science
Foundation (NSF) under Grant No.\ 2209912 and 2433781, directorate for Computer and Information Science and
Engineering (CSE), and Office of Advanced Cyberinfrastructure (OAC), and Grant No.\ 2511630, AST Division Of
Astronomical Sciences and MPS Directorate for Mathematical and Physical Sciences.

The Filament Segmentation Challenge 2026 is sponsored by the U.S. National Science Foundation (NSF) National Solar
Observatory (NSO).

This work utilizes GONG data obtained by the NSO Integrated Synoptic Program, managed by the National Solar
Observatory, which is operated by the Association of Universities for Research in Astronomy (AURA), Inc.\ under a
cooperative agreement with the National Science Foundation and with contribution from the National Oceanic and
Atmospheric Administration. The GONG network of instruments is hosted by the Big Bear Solar Observatory, High
Altitude Observatory, Learmonth Solar Observatory, Udaipur Solar Observatory, Instituto de Astrof{\'i}sica de
Canarias, and Cerro Tololo Interamerican Observatory.

\bibliographystyle{IEEEtran}
\bibliography{refs}

\end{document}